%% file: main_arxiv.tex
\documentclass[lettersize,journal]{IEEEtran}
\usepackage{xr}

\usepackage{amsmath,amsfonts}

\usepackage{algorithm}
\usepackage{algpseudocode}

\usepackage{array}
\usepackage[caption=false,font=normalsize,labelfont=sf,textfont=sf]{subfig}
\usepackage{textcomp}
\usepackage{stfloats}
\usepackage{url}
\usepackage{verbatim}
\usepackage{cuted}
\usepackage{graphicx}
\usepackage{hyperref}

\usepackage{cite}
\usepackage{nicefrac}       
\usepackage{mathrsfs}  
\usepackage{amsmath,amsfonts,amssymb,amsthm,booktabs,color,epsfig}
\usepackage{enumitem}
\usepackage{cleveref}
\usepackage{tikz}
\usepackage{pgfplots}
\usepgfplotslibrary{fillbetween}
\usepackage{comment}
\pgfplotsset{compat=newest}
\usepackage{subfig}
\usepackage{cancel}
\usepackage{bbm}

\usepackage{xcolor}
\newtheorem{proposition}{Proposition}
\newtheorem{lemma}{Lemma}

\newtheorem{definition}{Definition}
\theoremstyle{definition}
\newtheorem{remark}{Remark}

\newtheorem{assump}{}
\newenvironment{myassump}[2][]
{\renewcommand\theassump{#2}\begin{assump}[#1]}
  {\end{assump}}

\newcommand*{\VEC}[1]  {\ensuremath{\boldsymbol{#1}}}
\newcommand*{\MAT}[1]  {\ensuremath{\boldsymbol{#1}}}

\definecolor{myblue}{RGB}{14,135,201}
\definecolor{myorange}{RGB}{243,115,32}
\definecolor{mDarkBrown}{RGB}{198,103,29}
\definecolor{mDarkTeal}{HTML}{23373b}
\definecolor{mLightTeal}{HTML}{23373b}
\definecolor{mLightBlue}{HTML}{23373b}
\definecolor{mLightBrown}{HTML}{EB811B}
\definecolor{mLightGreen}{HTML}{14B03D}
\definecolor{B1}{RGB}{49,62,72} 
\definecolor{C1}{RGB}{124,135,143}
\definecolor{D1}{RGB}{213,218,223}
\definecolor{A2}{RGB}{198,11,70}
\definecolor{B2}{RGB}{237,20,91}
\definecolor{C2}{RGB}{238,52,35}
\definecolor{D2}{RGB}{243,115,32}
\definecolor{A3}{RGB}{124,42,144}
\definecolor{B3}{RGB}{125,106,175}
\definecolor{C3}{RGB}{198,103,29}
\definecolor{D3}{RGB}{254,188,24}
\definecolor{A4}{RGB}{0,78,125}
\definecolor{B4}{RGB}{14,135,201}
\definecolor{C4}{RGB}{0,148,181}
\definecolor{D4}{RGB}{70,195,210}
\definecolor{A5}{RGB}{0,128,122}
\definecolor{B5}{RGB}{64,183,105}
\definecolor{C5}{RGB}{140,198,62}
\definecolor{D5}{RGB}{213,223,61}

\DeclareMathOperator{\tr}{tr}
\DeclareMathOperator{\vvec}{vec}

\newcommand{\argmin}{\operatornamewithlimits{argmin}}

\usepackage{mathabx}

\usepackage{url}        
\usepackage{nicematrix}

\usepackage{float}
\usepackage{comment}

\begin{document}

\title{Covariance Maximum Likelihood Estimation for Matrix-Variate $t$-Distributions: A Unified Treatment Across Sample Regimes}

\author{Imen Ayadi,
Florent Bouchard,
Fréderic Pascal
 \thanks{I.Ayadi is with Univ. Lille, Inria, CNRS- CRIStAL, Centrale Lille. F.Bouchard and F.Pascal are with Université Paris-Saclay, CNRS, CentraleSupélec, laboratoire des signaux et systèmes, 3 rue Joliot-Curie, Gif-sur-Yvette, France.}
\thanks{This work is supported by the French National Research Agency (ANR) through the program UDOPIA (ANR-20-THIA-0013-01) and by France 2030 funding ANR-23-IACL-0003 -- DATAIA CLUSTER.}
}

\markboth{IEEE SIGNAL PROCESSING LETTERS}%
{Shell \MakeLowercase{\textit{et al.}}: A Sample Article Using IEEEtran.cls for IEEE Journals}


\maketitle
\begin{abstract}
The matrix-variate centered $t$-distribution is a heavy-tailed elliptical model over real $p\times n$ matrices, widely used to describe non-Gaussian multichannel signals. Estimating its covariance matrix by maximum likelihood amounts to solving a fixed-point equation, and the existence and uniqueness of its solution have so far been established only in the multivariate vector case ($n=1$) and in the regime $n\geq p$. This letter closes the remaining gap. We introduce a single sample condition that generalizes the conditions previously used in these two regimes, and we prove that, under it, the covariance maximum likelihood estimator exists and is unique for arbitrary integers $n$ and $p$
. We further establish that the estimator is strongly consistent and asymptotically normal in this general setting, recovering as special cases the asymptotic results previously known for $n=1$ and $n\geq p$. Numerical experiments illustrate its statistical behavior in the previously uncovered regime.
\end{abstract}


\section{Introduction}

Multichannel signals arising in radar and image processing~\cite{tuzel2008pedestrian,pascal2013parameter,mian2022overview}, biomedical signal analysis~\cite{barachant2011multiclass,chevallier2021review}, and related applications are naturally represented as $p \times n$ matrices, and many statistical learning tasks — classification, clustering, change detection — operate on their covariance matrices. When the data are corrupted by noise and outliers, the Gaussian assumption is inadequate, and matrix-variate elliptical distributions provide a flexible heavy-tailed alternative \cite{fang1990statistical,ollila2012complex}. Among them, the $t$-distribution is especially convenient, since the heaviness of its tails is governed by a single shape parameter. Estimating the covariance matrix of a matrix-variate $t$-distribution is therefore a central problem.

For a known shape parameter, the covariance maximum likelihood estimator (MLE) is the solution of a fixed-point equation. Its existence and uniqueness, together with its asymptotic properties, are well understood in two regimes: the multivariate vector case $n=1$, analyzed through the theory of $M$-estimators \cite{maronna1976robust, kent1991redescending}, and the matrix case $n \geq p$ \cite{ayadi2024ellipticalw}. The intermediate regime $1<n<p$ -- relevant in applications where the feature dimension exceeds the per-sample temporal support, such as space-time adaptive processing (STAP) \cite{robinson2021space} -- has remained open, because the sample conditions used in the two known regimes do not apply to it.

In this letter, we close this gap. We introduce a single sample condition that reduces to the condition previously used when $n=1$ and is automatically satisfied almost surely when $n\geq p$, and we prove that it guarantees the existence and uniqueness of the covariance MLE for arbitrary integers $n$ and $p$. We then establish the strong consistency and asymptotic normality of the estimator in this general setting; the corresponding proofs follow those of \cite{ayadi2024ellipticalw}, obtained there for $n\geq p$, with the adaptation required by the new sample condition. Numerical experiments illustrate these results in the regime  $1<n<p$, which the existing theory did not cover. 

The letter is organized as follows. Section \ref{sec:background} recalls the matrix-variate centered $t$- distribution and the covariance MLE in the known regimes; Section \ref{sec:novel} states the sample condition and establishes existence, uniqueness, algorithms for computation, and the asymptotic behavior in all possible regimes; Section \ref{sec:exps} reports the numerical experiments. Finally, concluding remarks and perspectives are drawn in Section~\ref{sec:conclusion}.
 \vspace{-0.2cm}

\section{Background on the estimation of covariance matrix for matrix-variate \texorpdfstring{$t$}{t}- distributions}
\label{sec:background}

Matrix-variate $t$- distributions over $\mathbb{R}^{p\times n}$ (where
$n,p \in \mathbb{N}^{*}$)  generalize the matrix-variate Gaussian distribution~\cite{teng1989generalized,caro2014generalized,ayadi2024elliptical}. In particular, when $n=1$, we talk about vector-variate or multivariate $t$- distributions over $\mathbb{R}^p$. 
A $t$- distribution is characterized by a shape parameter $\nu>0$, which controls the heaviness of its
tails: the smaller $\nu$ is, the heavier the tail becomes.
In this section, after recalling the definition of the distribution,
we tackle the question of estimating the covariance matrix, the main parameter of $t$- distributions, using maximum likelihood estimation (MLE). 

Recall that the matrix-variate Gaussian distribution basically corresponds to the distribution of a matrix whose columns are independently and identically distributed (IID) random Gaussian vectors.
More precisely, a random matrix $\MAT X\in\mathbb{R}^{p\times n}$ drawn from the centered Gaussian distribution $\mathcal{N}_{p\times n}(\MAT 0,\MAT\Sigma)$ with covariance matrix $\MAT\Sigma\in\mathcal{S}_p^{++}$ 
is such that the columns $\{\VEC x_j\}_{j=1}^n$ of $\MAT X$ are $n$ IID random vectors drawn from the multivariate centered Normal distribution $\mathcal{N}_p(\VEC 0,\MAT\Sigma)$.
In the $t$- extension, $\MAT X$ no longer has IID columns drawn from the multivariate Normal distribution~\cite{teng1989generalized,ayadi2024elliptical}.
A formal definition of the $t$- distribution is provided in Definition~\ref{def:EW}.

\begin{definition}[$t$- distribution~\cite{anderson1958introduction,teng1989generalized,caro2014generalized}]
\label{def:EW}
    The centered $t$- distribution $t_{p\times n}(\MAT 0,\MAT\Sigma,\nu)$, with a covariance matrix $\MAT\Sigma\in\mathcal{S}_p^{++}$, a shape parameter $\nu$, is the distribution whose random matrices $\MAT X\in\mathbb{R}^{p\times n}$ admit the probability density function
   \begin{multline}
    \label{eq:PDF}
    f(\MAT{X}|\MAT{\Sigma}) = |\MAT{\Sigma}|^{-\frac{n}{2}} h(\tr(\MAT{\Sigma}^{-1}\MAT{X}\MAT{X}^\top)) \ ; \\h( t)=(\pi\nu)^{-np/2} \frac{\Gamma(\frac{\nu+np}{2})}{\Gamma(\frac{\nu}{2})}  
   \left(1+\frac{t}{\nu}\right)^{-\frac{\nu+np}{2}},
\end{multline}
    where $|\cdot|$ and $\tr(\cdot)$ denote the determinant and trace operators, and
   $\Gamma(\cdot)$ is the Gamma function.
    %
\end{definition}
\begin{remark}
   In general, the matrix-variate elliptical distributions, including the $t$- distribution, have two covariance matrices~\cite{anderson1958introduction,teng1989generalized} that are symmetric positive semidefinite: a spatial covariance matrix controlling the covariance of the columns and a temporal covariance matrix controlling the covariance of rows. In this paper, we restrict ourselves to the temporal covariance matrix as $\MAT I_n$, and we deal only with non-degenerate distributions \textit{i.e.} with a definite covariance matrix $\MAT \Sigma \in \mathcal{S}_p^{++}$.
\end{remark}
Now, we focus on the estimation of the covariance matrix $\MAT \Sigma$ for the $t$-distribution when its shape parameter is known. 
Thus, the parameter space is $\mathcal{S}_p^{++}$,
 which is a smooth manifold~\cite{lee2010introduction}.
%
The already-derived properties of such an estimator concern only the multivariate case ($n=1$) and the matrix-variate case where $n\geq p$. In this section, we recall the conditions of its existence and uniqueness, an algorithm to compute it, and its asymptotic behavior.\\ 

Given $\{\MAT X_k\}_{k=1}^K$ IID samples drawn from $t_{p\times n}(\MAT 0,\MAT\Sigma, \nu)$, our goal is to estimate their covariance matrix $\MAT\Sigma$, supposed non-singular (\textit{i.e.} $\MAT\Sigma \in\mathcal{S}_p^{++}$). Its maximum likelihood estimator (MLE), denoted by $\widehat{\MAT\Sigma}_K$, is a solution to the optimization problem 
\begin{equation}
    \widehat{\MAT\Sigma}_K = \underset{\MAT W \in \mathcal{S}_p^{++}}{\argmin} \ L(\MAT W),
    \label{eq:optim}
\end{equation} 
where $L$ is the corresponding negative log-likelihood, given by (up to an additive constant):
\begin{equation}
    L(\MAT W) = \frac{nK}{2} \log|\MAT W| - \sum_{k=1}^K \log(h(\tr(\MAT W^{-1}\MAT S_k)),
\label{eq:eW_loglikelihood}
\end{equation}
 $$\text{where}\qquad \MAT S_k = \MAT X_k \MAT X_k^\top \in\mathcal{S}_p^+,$$
denotes the sample covariance matrix (SCM) of $\MAT X_k$ up to a scale.  We would mention that the distribution of each $\MAT S_k$ is the $t$-Wishart distribution, denoted as $t\textup{-}\mathcal{W}(n,\MAT \Sigma)$~\cite{caro2014generalized,ayadi2024elliptical} when $n\geq p$. In the case where the samples are drawn from the centered matrix-variate Gaussian distribution (\textit{i.e.} $\nu=+\infty$), the covariance MLE is known in a closed form and is also called the Wishart estimator:
\begin{equation}
    \label{eq:mleW}
\widehat{\MAT\Sigma}_K^\mathcal{N} = \frac{1}{nK}\sum_{k=1}^K \MAT S_k.
\end{equation}

As $\mathcal{S}_p^{++}$ is open and $L$ is differentiable, any local
minimizer of $L$ is a critical point of $L$, \emph{i.e.}, it is a point where its Euclidean gradient is zero. Moreover, $L$ is strictly geodesically convex over $\mathcal{S}_p^{++}$ \cite{ayadi2024ellipticalw}, which implies that any local minimizer is a global one and it is unique. Therefore, $\widehat{\MAT\Sigma}_K$ is the critical point of $L$, if exists. This is equivalent that the covariance MLE $\widehat{\MAT\Sigma}_K$ is the solution of the fixed-point equation:
\begin{equation}
    \widehat{\MAT\Sigma}_{K} = F( \widehat{\MAT\Sigma}_K),
    \label{eq:fixed_true}
\end{equation}
with $F:\MAT W \mapsto \frac{1}{nK}\sum_{k=1}^K u(\tr(\MAT W^{-1} \MAT S_k)) \MAT S_k$, and $u(t) = \frac{\nu+np}{\nu+t}.$
\subsection{Existence and uniqueness} 
\subsubsection{Case \texorpdfstring{$n=1$}{n=1}}
In the vector case, \cite{kent1991redescending} proved that the covariance MLE is the same unique solution of Equation \eqref{eq:fixed_true} under the following condition:
 \begin{myassump}{(A)}
    \label{ass:a0}
    For any subspace $\mathcal{V}$ of $\mathbb{R}^p$ of dimension $\leq p-1$,
    \begin{equation*}
        \frac{1}{K}\sum_{k=1}^K\mathbf{1}(\MAT X_k \in \mathcal{V}) < 1 - \frac{p-\text{dim}(\mathcal{V})}{p+\nu} \ \ \ \mbox{a.s.}
    \end{equation*}
    \end{myassump}
\begin{remark}
    To prove the existence, \cite{maronna1976robust} used a stronger condition on samples, namely that for any subspace $\mathcal{V}$ of dimension $\leq p-1$, $$\frac{1}{K}\sum_{k=1}^K\mathbf{1}(\MAT X_k \in \mathcal{V})<1- \frac{p}{p+\nu}.$$ When $\nu$ is too small, this condition becomes much stronger than needed~\cite{kent1991redescending}. 
\end{remark}
    
We point out that for sufficiently large sample size, the existence and uniqueness of the covariance MLE is ensured almost surely. In fact, let us suppose that $K\geq p$. As $t_{p}(\MAT 0, \MAT\Sigma, \nu)$ is a continuous distribution with a definite covariance matrix, then $K$ IID samples are almost surely linearly independent. Thus, $\sum_{k=1}^K\mathbf{1}(\MAT X_k \in \mathcal{V})\leq \text{dim}(\mathcal{V})$ almost surely. Since $\frac{\text{dim}(\mathcal{V})}{K}\leq \frac{\text{dim}(\mathcal{V})}{p}<\frac{\text{dim}(\mathcal{V})+\nu}{p+\nu}$, then Assumption~\ref{ass:a0} holds.  
\subsubsection{Case \texorpdfstring{$n\geq p$}{}}
In the matrix-case when $n\geq p$, it was shown in \cite{ayadi2024ellipticalw} that Equation \eqref{eq:fixed_true} admits a unique solution over $\mathcal{S}_p^{++}$, without any additional requirement on samples. 
\vspace{-0.2cm}
\subsection{Computation algorithms}
\label{subsec:compute}
As no closed form exists either in the vector case or when $n\geq p$, one needs an iterative algorithm. The most intuitive way is to transform Equation~\eqref{eq:fixed_true} into a simple fixed-point algorithm, which was proved to converge (from any starting SPD matrix) to the covariance MLE under the assumptions of existence and uniqueness of the covariance MLE (see \cite{maronna1976robust} for $n=1$ and Proposition 5 of \cite{ayadi2024ellipticalw} for $n\geq p$).
\vspace{-0.2cm}
\subsection{Asymptotic behavior}
The asymptotic behavior of this estimator was extensively discussed in \cite{ayadi2024ellipticalw} when $n\geq p$ and in \cite{maronna1976robust,bilodeau1999theory} for the vector case. First, it is strongly consistent in the vector case~\cite{maronna1976robust} and when $n>p+1$~\cite{ayadi2024ellipticalw} \emph{i.e.}
    $\widehat{\MAT\Sigma}_K \overset{\text{a.s.}}{\underset{K\to+\infty}{\to}}\MAT\Sigma$.
Furthermore, the covariance MLE is proved to be asymptotically normal\footnote{$\vvec$ denotes the vectorization operator;  $\overset{\text{a.s.}}{\underset{K\to \infty}{\longrightarrow}}$ and $\overset{(d)}{\underset{K\to \infty}{\longrightarrow}}$  stand for the convergence almost surely and the convergence in distribution, respectively.} both in the vector case~\cite{maronna1976robust, tyler1987distribution} and the matrix case when $n\geq p+1$ \cite{ayadi2024ellipticalw}:
   \begin{equation}
    \sqrt{K} \vvec\left( \widehat{\MAT\Sigma}_K - \MAT\Sigma\right) \overset{(d)}{\underset{K\to \infty}{\longrightarrow}} \mathcal{N}_{p^2}(\VEC 0, \MAT \Delta),
    \label{eq:normal_true}
\end{equation}
\begin{equation}
\label{eq:asymp_true}
    \MAT\Delta = \sigma_{1}^{\infty} (\MAT I_{p^2}+\MAT K_{pp})(\MAT \Sigma \otimes \MAT\Sigma) + \sigma_{2}^{\infty} \vvec(\MAT \Sigma) \vvec(\MAT \Sigma)^\top,
\end{equation}
$\sigma_{1}^{\infty}=\frac{1}{n}\left(1+\frac{2}{\nu+np}\right)$, and $\sigma_{2}^{\infty}=\frac{2}{\nu}\left(1+\frac{2}{\nu+np}\right)$. Consequently, $\widehat{\MAT\Sigma}_K$ is intrinsically-Fisher consistent:
\begin{equation}
K\times E[\delta^2(\widehat{\MAT\Sigma}_K,\MAT\Sigma)] \underset{K\to \infty}{\longrightarrow} \frac{p(p+1)}{2},
\label{eq:cramer_true}
    \end{equation}  
where $\delta$ is the distance induced by Fisher Information Metric (FIM) 
of $t$- distributions over $\mathcal{S}_p^{++}$  \cite{ayadi2023elliptical,ayadi2024ellipticalw} defined as:
\begin{multline}
    \delta^2(\MAT \Sigma,\tilde{\MAT \Sigma}) =  \frac{n}{2}\frac{\nu+np}{\nu+np+2}\|\log(\MAT{\Sigma}^{-1/2}\widetilde{\MAT{{\Sigma}}}\MAT \Sigma^{-1/2})\|_2^2\\
- \frac{n^2}{2(\nu+np+2)}\left(\log|\MAT{\Sigma}^{-1}\widetilde{\MAT{{\Sigma}}}|\right)^2,\quad \forall\MAT \Sigma,\tilde{\MAT \Sigma} \in \mathcal{S}_p^{++}.
\label{eq:fim_dist}
\end{multline}
\section{Novelties on the estimation of the covariance matrix for \texorpdfstring{$t$}{t}-distributions}
\label{sec:novel}
In this section, we suggest completing the study of the covariance matrix for $t$- distributions in the general case, more specifically, filling the gap in the regime $1<n<p$. First, we present a condition to ensure the existence and uniqueness of the covariance MLE that covers in particular, Assumption~\ref{ass:a0}. Second, we investigate the asymptotic behaviour of this estimator for any $n$ and $p$. We point out that the computation algorithms remain exactly the same as in the cases $n=1$ and $n\geq p$, treated in Section~\ref{subsec:compute}. We prove only Lemma~\ref{lem:base} and Proposition~\ref{prop:exist} below, as they are novel; the remaining proofs, being analogous to the $n\geq p$ case of~\cite{ayadi2024ellipticalw}, are deferred to the Supplementary Materials.
\vspace{-0.2cm}
\subsection{Existence and uniqueness}
To deal with the existence and uniqueness of the solution of Equation~\eqref{eq:fixed_true} in the remaining cases (\textit{i.e.} $1<  n<p$), we suggest the following condition:
 \begin{myassump}{(B)}
    \label{ass:a1}
    For any subspace $\mathcal{V}$ of $\mathbb{R}^{p\times n}$ of dimension $\leq n(p-1)$,
    \begin{equation*}
        \frac{1}{K}\sum_{k=1}^K\mathbf{1}(\MAT X_k \in \mathcal{V}) < 1 - \frac{np-\text{dim}(\mathcal{V})}{np+\nu} \ \ \ \mbox{a.s.}
    \end{equation*}
    \end{myassump}
Assumption~\ref{ass:a0} is a special case of Assumption~\ref{ass:a1} when $n=1$. 
When $n\geq p$, we recall that since $\MAT \Sigma$ is non-singular, then, for $\MAT X \sim t_{p\times n}(\MAT 0, \MAT \Sigma,\nu)$, one has $P(\text{rank}(\MAT X)=p) =1$. This means that Assumption~\ref{ass:a1} is valid when $n\geq p$ almost surely, which meets the results of~\cite{ayadi2023elliptical}.
It remains to demonstrate that Assumption~\ref{ass:a1} suffices for the missing regime in the literature. 
Proposition \ref{prop:exist} establishes the existence and uniqueness of the covariance MLE for any integers $n$ and $p$. To prove it, we need the following lemma:
\begin{lemma}
\label{lem:base}
  Assume Assumption \ref{ass:a1}. Let $K \in \mathbb{N}^*$ and $\nu>0$. For each  $r>0$ verifying  that  $F(r \MAT I_p)\preceq r \MAT I_p$, the sequence $(\MAT W_\ell)_{\ell\in \mathbb{N}}$ defined recursively as $\MAT W_{\ell+1} = F(\MAT W_{\ell})$ with $\MAT W_0 = r \MAT I_p$,
    converges to a matrix $\MAT W \in \mathcal{S}_p^{++}$ satisfying $F(\MAT W)=\MAT W$.
\end{lemma}
\begin{proof}[\textbf{Proof of Lemma~\ref{lem:base}}]
 We organize the proof into $3$ steps:\\
    \underline{Step 1:} First, we demonstrate that if $\MAT W \in \mathcal{S}_p^{++}$, then $F(\MAT W) \in \mathcal{S}_p^{++}$. In fact, $F(\MAT W) \in \mathcal{S}_p$ is a sum of symmetric positive semidefinite matrices. Suppose by absurd that $\exists\VEC z\neq 0$ such that $\VEC z^\top F(\MAT W)\VEC z= 0$.
    Therefore, $\forall k$, $\VEC z^\top\MAT S_k\VEC z=0$ \emph{i.e.} $\MAT X_k \in \mathcal{V}:=\{ \MAT V \in \mathbb{R}^{p\times n}|\MAT V^\top z=
    \VEC 0\}$. This contradicts Assumption \ref{ass:a1}.\\
     \underline{Step 2:} We now show that the sequence $(\MAT W_\ell)_\ell$ is well defined and converges to a finite limit on $\mathcal{S}_p^{+}$.
By simple recurrence, we can easily show that $\MAT W_\ell \in \mathcal{S}_p^{++},\quad \forall \ell \in \mathbb{N}$ (using \textbf{Step 1}). Then, we can demonstrate recursively that $\forall \ell \in \mathbb{N}, \MAT W_{\ell+1}\preceq \MAT W_\ell$. In fact, if $\MAT W_\ell \preceq \MAT W_{\ell-1}$, then, $\MAT W_{\ell-1}^{-1}\preceq \MAT W_\ell^{-1}$, then $\MAT X_k^\top\MAT W_{\ell-1}^{-1}\MAT X_k\preceq \MAT X_k^\top\MAT W_\ell^{-1}\MAT X_k$ then $\tr(\MAT W_{\ell-1}^{-1}\MAT S_k) \leq \tr(\MAT W_{\ell}^{-1}\MAT S_k)$. 
Since $u$ is non-increasing, $u(\tr(\MAT W_{\ell}^{-1}\MAT S_k)) \leq u(\tr(\MAT W_{\ell-1}^{-1}\MAT S_k))$ and thus, $F(\MAT W_{\ell}) \preceq F(\MAT W_{\ell-1})$, that is $\MAT W_{\ell+1}\preceq \MAT W_\ell$.\\
As $(\MAT W_\ell)_\ell$ is a non-increasing sequence, $\lim_{\ell\to\infty}\MAT W_\ell$ exists in $\mathcal{S}_p^+$. We denote this limit $\MAT W$.\\ 
\underline{Step 3:} 
Suppose by absurd that $\MAT W$ is singular. 
We denote $\mathcal{V}$ its range space and let $r=\textup{dim}(\mathcal{V})$. 
Let $\mathcal{V}_\ell$ be the space spanned by the eigenvectors of $\MAT W_\ell$ associated to its $r$ largest eigenvalues. We introduce $\MAT P$ and $\MAT P_\ell$ the orthogonal projection matrices into $\mathcal{V}$ and $\mathcal{V}_\ell$, respectively.
 Let $\mathcal{H} := \{\MAT X\in \mathbb{R}^{p\times n} |\ \MAT P \MAT X = \MAT X\}$. Thus, $\textup{dim}(\mathcal{H})=nr$.\\
When $\MAT X \notin \mathcal{H}$:\\
    (i) Let $\lambda_\ell$ be the smallest eigenvalue of $\MAT W_\ell$. Then, $\lambda_\ell \underset{\ell\to\infty}{\longrightarrow}0$.   We have $\tr(\MAT W_\ell^{-1}\MAT X\MAT X^\top)\geq \frac{\|\MAT X\|_2^2}{\lambda_\ell}\underset{\ell\to\infty}{\longrightarrow}+\infty$.\\
    (ii) $\MAT P_\ell \MAT X \underset{\ell\to\infty}{\not\longrightarrow} \MAT X$. Then, $\frac{\tr((\MAT I_p-\MAT P_\ell)\MAT W_\ell^{-1}\MAT X\MAT X^\top)}{\tr(\MAT W_\ell^{-1}\MAT X\MAT X^\top)}\underset{\ell \to \infty}{\longrightarrow}1$.\\
    (iii) $\tr(\MAT P_\ell) \underset{\ell\to\infty}{\longrightarrow}\tr(\MAT P)= \textup{rank}(\MAT P) = r$. \\
Furthermore, as $F(\MAT W_\ell) \preceq \MAT W_\ell$, then, $(\MAT I_p -\MAT P_\ell)\MAT W_\ell^{-1}F(\MAT W_\ell) \preceq \MAT I_p -\MAT P_\ell$. By applying the trace operator, one has, $\frac{1}{nK}\sum_{k=1}^K \Psi(\tr(\MAT W_\ell^{-1}\MAT S_k)) \frac{\tr((\MAT I_p -\MAT P_\ell)\MAT W_\ell^{-1}\MAT S_k)}{\tr(\MAT W_\ell^{-1}\MAT S_k)}  \leq p - \tr(\MAT P_\ell).$ 
In particular,
$\frac{1}{nK}\sum_{k=1}^K \Psi(\tr(\MAT W_\ell^{-1}\MAT S_k)) \frac{\tr(\MAT W_\ell^{-1}(\MAT I_p-\MAT P_\ell)\MAT S_k)}{\tr(\MAT W_\ell^{-1}\MAT S_k)} \mathbf{1}(\MAT X_k \notin \mathcal{H})  \leq p - \tr(\MAT P_\ell)$. When $\ell \to +\infty$, we get $\frac{\nu+np}{nK}\sum_{k=1}^K\mathbf{1}(\MAT S_k \notin \mathcal{H})  \leq p - r$, which contradicts Assumption \ref{ass:a1}.
    \end{proof} 
\begin{proposition}
\label{prop:exist}
    Let $n,p \in \mathbb{N}^*$. Assume that Assumption~\ref{ass:a1} holds. Then, the covariance MLE $\widehat{\MAT \Sigma}_K$ is the unique solution in $\mathcal{S}_p^{++}$ of the fixed-point equation \eqref{eq:fixed_true}.
\end{proposition} 
\begin{proof}[\textbf{Proof of Proposition~\ref{prop:exist}}]
    First, let us prove that there exists $r_0>0$ such that $\forall r>r_0$, $F(r\MAT I_p)\preceq r\MAT I_p$. 
    For $\VEC z \in \mathbb{R}^p$ such that $\|\VEC z\|_2=1$, $\frac{1}{r}\VEC z^\top F(r\MAT I_p)\VEC z=\frac{1}{nK}\sum_{k=1}^K\Psi\left( \frac{\tr(\MAT S_k)}{r}\right) \frac{\VEC z^\top\MAT S_k\VEC z}{\tr(\MAT S_k)}$.
    Since $\underset{r\to +\infty}{\lim}\Psi\left( \frac{\tr(\MAT S_k)}{r}\right)=0$, $\underset{r\to +\infty}{\lim}\underset{\|\VEC z\|_2=1}{\sup}\frac{\VEC z^\top F(r\MAT I_p)\VEC z}{r}=0$ and thus, $\exists r_0>0$ such that $\forall r \geq r_0$, $\underset{\|\VEC z\|_2=1}{\sup}\VEC z^\top F(r\MAT I_p)\VEC z\leq r$, \emph{i.e.}, $F(r\MAT I_p) \preceq r\MAT I_p$. Second, 
   we construct $(\MAT W_\ell)_\ell$ as $\MAT W_0 = r_0\MAT I_p$ and $\MAT W_{\ell+1}= F(\MAT W_\ell)$. Using Lemma~\ref{lem:base}, $\MAT W_\ell$ converges to $\MAT W \in \mathcal{S}_p^{++}$ satisfying \eqref{eq:fixed_true}.
    Once a solution exists, it is a critical point of $L$, thus, a global minimizer of $L$. The strict geodesic convexity of $L$ ensures the uniqueness of this solution. 
\end{proof}

As mentioned for Assumption~\ref{ass:a0}, for sufficiently large sample size, the existence and uniqueness of the covariance MLE is guaranteed almost surely. In fact, when $K\geq np$, the $\MAT X_k$'s are almost surely linearly independent. Thus, for a subspace $\mathcal{V}$ of dimension $\leq n(p-1)$, one has $\frac{1}{K}\sum_{k=1}^K\mathbf{1}(\MAT X_k \in \mathcal{V})\leq \frac{\text{dim}(\mathcal{V})}{K}<\frac{\text{dim}(\mathcal{V})+\nu}{np+\nu}$, then Assumption~\ref{ass:a1} holds.

\begin{remark}
    When $n<p$, each sample scatter $\MAT S_k$ has rank $n<p$ and is thus singular; no single observation is informative enough to identify $\MAT \Sigma \in \mathcal{S}_p^{++}$
. The covariance MLE nonetheless exists and is full rank as soon as sufficiently many scatters jointly span $\mathbb{R}^p$, which is precisely what Assumption \ref{ass:a1} quantifies: it lower-bounds the sample mass outside every proper subspace. This is the essential difference with the regime 
$n\geq p$, where each $\MAT S_k$ is almost surely full rank and existence holds without any condition on the samples \cite{ayadi2024ellipticalw}.
\end{remark}

\subsection{Computation algorithms}
\label{subsec:algos}
Under Assumption \ref{ass:a1}, which ensures the existence and the uniqueness of the covariance MLE, we prove the convergence of the fixed-point algorithm 
in Proposition \ref{prop:fix_alg} 
for any integers $n,p$ with no additional assumptions. 
\begin{proposition}[Fixed-point algorithm]
     For any starting point ${\MAT \Sigma}_0 \in \mathcal{S}_p^{++}$, the sequence $({\MAT\Sigma}_t)_t$ generated by the fixed-point equation \eqref{eq:fixed_true} \emph{i.e.} ${\MAT\Sigma}_{t+1} = F({\MAT\Sigma}_t)$ converges to $\widehat{\MAT\Sigma}_K$.
     \label{prop:fix_alg}
\end{proposition}

\begin{remark}
    Interestingly, we can leverage Riemannian optimization framework and use the Riemannian Gradient Descent algorithm for example to derive the covariance MLE. Such an algorithm was already proposed for the vector case \cite{bouchard2021riemannian}, and when $n\geq p$ \cite{ayadi2023elliptical}. It also works in the intermediate case ($1<n<p$); the algorithm is exactly the same as in the case $n\geq p$. It generates a sequence that converges superlinearly to the covariance MLE for any integers $n,p$; the convergence proof given in Proposition 4.10 of \cite{ayadi2025robust} works for all regimes. 
\end{remark}
\subsection{Asymptotic behavior}
Furthermore, we can extend the previous results about the asymptotic behavior ($K \to +\infty$) of the covariance MLE in the general case, namely its strong consistency (Proposition~\ref{prop:consist}) and its asymptotic normality (Proposition~\ref{prop:normal}) for any integers $n$ and $p$. We point out that the proof of Proposition~\ref{prop:consist} needs Lemma \ref{lem:bound_inv_bis} (which requires itself the concentration inequality established in Lemma \ref{lem:bound_proba}) and Lemma \ref{lem:bound_norm} that establish bounds for the smallest and the largest eigenvalues of the covariance MLE for sufficiently large sample size, respectively. 
 Thus, Lemmas \ref{lem:bound_norm} and \ref{lem:bound_inv_bis} guarantee that $\widehat{\MAT\Sigma}_{K}$ remains in a compact set when $K$ is sufficiently large. 
\begin{lemma}
    \label{lem:bound_proba} 
    Let $\MAT X \sim t_{p\times n}(\MAT 0,\MAT \Sigma,\nu)$. Then, $\forall a\in]0,1[$, $\exists b>0$, 
    \begin{equation*}
        \sup_{\|\VEC z\|_2=1} P(\|\MAT X^\top \VEC z \|_2^2\leq b) \leq 1- a .
    \end{equation*}
\end{lemma}

\begin{lemma}
\label{lem:bound_inv_bis} 
   There exists $B>0$ (that does not depend on $K$) such that $\forall K \in \mathbb{N}^*,\quad\|\widehat{\MAT\Sigma}_{K}^{-1}\| \leq B \qquad \mbox{a.s.}$.
\end{lemma}

 \begin{lemma}
    \label{lem:bound_norm} 
    There exists $A>0$ (that does not depend on $K$) such that, $\underset{K\to+\infty}{\lim \sup} \quad\|\widehat{\MAT\Sigma}_{K}\| \leq A\qquad \mbox{a.s.}$.
\end{lemma} 
\begin{proposition}
\label{prop:consist}
    The covariance MLE is strongly consistent.
\end{proposition} 
\begin{proposition}
\label{prop:normal}
    The covariance MLE is asymptotically normal:
    \begin{equation*}
    \sqrt{K} \vvec\left( \widehat{\MAT\Sigma}_K - \MAT\Sigma\right) \overset{(d)}{\underset{K\to \infty}{\longrightarrow}} \mathcal{N}_{p^2}(\VEC 0, \MAT \Delta),
\end{equation*}
where $\MAT \Delta$ is given by Equation~\eqref{eq:asymp_true}. Consequently, $\widehat{\MAT\Sigma}_K$ is intrinsically-Fisher consistent:
\begin{equation}
K\times E[\delta^2(\widehat{\MAT\Sigma}_K,\MAT\Sigma)] \underset{K\to \infty}{\longrightarrow} \frac{p(p+1)}{2}.\label{eq:mle_perf}
    \end{equation}  
\end{proposition}  

\begin{remark}\label{rk:wishart_perf}
    To compare the performance of the Wishart estimator $\widehat{\MAT\Sigma}^\mathcal{N}_K$ to the covariance MLE, we derive its asymptotic estimation error. In fact, for $\nu>2$, using the strong large numbers law, $\widehat{\MAT\Sigma}_K^\mathcal{N} \overset{\text{a.s}}{\underset{K\to+\infty}{\to}}\frac{\nu}{\nu-2}\MAT\Sigma$. Using the continuous mapping and the dominated convergence theorems, then:
    \begin{equation*}
        \lim_{K\to\infty}E[\delta^2(\widehat{\MAT\Sigma}_K^\mathcal{N} ,\MAT\Sigma)]=\frac{np\nu}{2(\nu+np+2)} \log\left(\frac{\nu}{\nu-2}\right)^2,\, \nu>4.
        \label{eq:wishart_perf}
        \end{equation*}
\end{remark}

\section{Numerical experiments}
\label{sec:exps}
To validate the interest of the maximum likelihood estimators derived in Section~\ref{sec:novel}, numerical experiments are conducted on simulated data drawn from the centered matrix-variate $t$- distributions.
We set $p=10$ and we randomly generate a center $\MAT{\Sigma}\in\mathcal{S}^{++}_p$.
For $K\in\{ 100,500,700,1000,2000,5000,7000\}$, we draw IID samples $\{\MAT{X}_k\}_{k=1}^K$ from $t_{p\times n}(\MAT 0, \MAT\Sigma, \nu)$, with $n=3$ and  $\nu\in\{5,100\}$.
For each setting, $100$ data sets are simulated. We compare two different estimation algorithms: the Wishart estimator $\MAT{\widehat{\Sigma}}_K^{\mathcal{N}}$ defined in~\eqref{eq:mleW}; and the covariance MLE $\widehat{\MAT\Sigma}_K$ .
The latter is computed with the fixed-point algorithm presented in Section \ref{subsec:algos}.
To evaluate the estimation error, we employ the Fisher information  distance~\eqref{eq:fim_dist} between the true center and estimators.
\vspace{-0.6cm}
\begin{figure}[h!]
\hspace{-0.85cm}
    \centering
     \scalebox{0.85}{\input{new_figures/fig_spl}}  

    \vspace*{-10pt}
    \caption{Estimation error of the Wishart estimator and covariance MLE as a function of the sample size. The intrinsic Fisher bound \eqref{eq:mle_perf} and the Wishart bound \eqref{eq:wishart_perf} are also displayed.}
    \label{fig:fig_spl}
\end{figure}
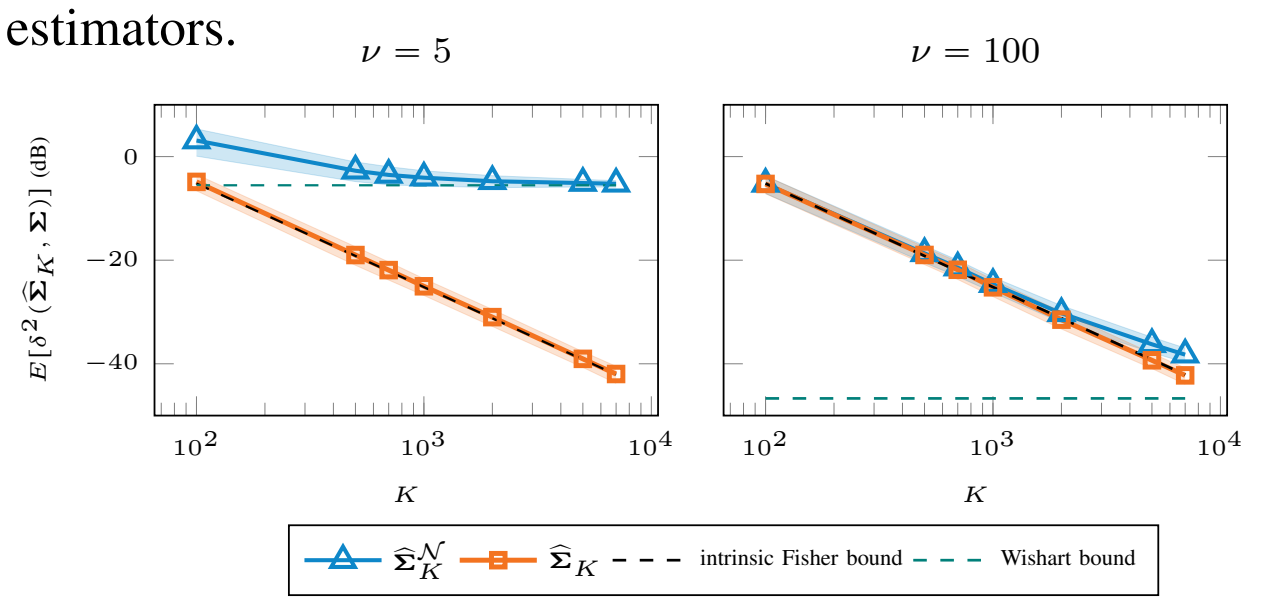

Figure~\ref{fig:fig_spl} displays the means and the standard deviations of the errors and the performance bounds of each considered estimator.
It shows the outperformance of the covariance MLE over the Wishart estimator. For $\nu=5$, when random matrices are far from Gaussianity, the accuracy of $\widehat{\MAT\Sigma}^\mathcal{N}_K$ is far
from the one of $\widehat{\MAT\Sigma}_K$, especially as $K$ grows. When $\nu=100$, random matrices get closer to the Gaussian distribution,
and the performance of the Wishart estimator gets closer to the performance of
the covariance MLE. 
It is still a little inferior, especially for large values of $K$.
In fact, the expected error measure for the Wishart estimator converges to the limit derived in Remark \ref{rk:wishart_perf}. Meanwhile, the covariance MLE actually reaches the intrinsic Fisher bound \eqref{eq:mle_perf}.
\section{Conclusion \& perspectives}
\label{sec:conclusion}
In this letter, we completed the maximum likelihood theory of the covariance matrix of the centered matrix-variate $t$- distribution with known shape parameter. A single sample condition yields existence and uniqueness of the covariance MLE for arbitrary integers $n$ and $p$, closing the open regime $1<n<p$; the estimator is moreover strongly consistent, asymptotically normal, and Fisher-efficient, with the usual algorithms carrying over unchanged. Future directions include the case of an unknown shape parameter,
general Kronecker-structured or low-rank covariances.

\bibliographystyle{IEEEtran}
\bibliography{ref}





\newpage
\hfill
\newpage
\begin{strip}
\begin{center}
     \Large\bfseries
     Supplementary Materials for ``Covariance Maximum Likelihood Estimation for Matrix-Variate $t$-Distributions: A Unified Treatment Across Sample Regimes''
 \end{center}
\end{strip}

\input{supplementary_arxiv}

\end{document}

%% file: new_figures/fig_spl.tex
\pgfplotsset{every tick label/.append style={font=\tiny}}
\definecolor{myblue}{RGB}{14,135,201}
\definecolor{myorange}{RGB}{243,115,32}
\definecolor{A5}{RGB}{0,128,122}

\def\func(#1,#2,#3){20*(log10((#1)/2)+log10((#2)*(#3)/((#1)+(#2)*(#3)+2))+2*log10(ln((#1)/((#1)-2))))}
    \begin{tikzpicture}
    \begin{semilogxaxis}[
        width  =5.5cm,
        height =4cm,
        at     ={(0,0)},
        xlabel      = {\tiny$K$},
        ymin        = -50,
        ymax        = 10,
        %
        ylabel = {\tiny $E[\delta^2(\widehat{\MAT\Sigma}_K,\MAT\Sigma)]$ (dB)},
        %
        title = {\footnotesize$\nu=5$},
        ]
\addplot[color=myblue,opacity=0.2,line width=0.1pt, forget plot, name path=A] table [x=k,y expr=20*log10(\thisrow{wishart_err_riem_mean}+\thisrow{wishart_err_riem_std}),col sep=comma] {./new_figures/_n3_p10_df5_MC100_cond10.txt};

\addplot[color=myblue,opacity=0.2,line width=0.1pt, forget plot, name path=B] table [x=k,y expr=20*log10(\thisrow{wishart_err_riem_mean}-\thisrow{wishart_err_riem_std}),col sep=comma] {./new_figures/_n3_p10_df5_MC100_cond10.txt};

\addplot[color=myblue,opacity=0.2, forget plot] fill between[of=A and B];

\addplot[color=myblue,line width=0.9pt,mark=triangle,mark size=3pt] table [x=k,y expr=20*log10(\thisrow{wishart_err_riem_mean}),col sep=comma] {./new_figures/_n3_p10_df5_MC100_cond10.txt};
\addplot[color=myorange,opacity=0.2,line width=0.1pt, forget plot, name path=A] table [x=k,y expr=20*log10(\thisrow{twishart_err_riem_mean}+\thisrow{twishart_err_riem_std}),col sep=comma] {./new_figures/_n3_p10_df5_MC100_cond10.txt};

\addplot[color=myorange,opacity=0.2,line width=0.1pt, forget plot, name path=B] table [x=k,y expr=20*log10(\thisrow{twishart_err_riem_mean}-\thisrow{twishart_err_riem_std}),col sep=comma] {./new_figures/_n3_p10_df5_MC100_cond10.txt};

\addplot[color=myorange,opacity=0.2, forget plot] fill between[of=A and B];

\addplot[color=myorange,line width=1.1pt,mark=square,mark size=1.5pt] table [x=k,y expr=20*log10(\thisrow{twishart_err_riem_mean}),col sep=comma] {./new_figures/_n3_p10_df5_MC100_cond10.txt};
 \addplot[color=black,dashed,line width=0.5pt] table [x=k,y expr=20*log10(\thisrow{crb}),col sep=comma] {./new_figures/_n3_p10_df5_MC100_cond10.txt};

\addplot[color=A5,dashed,line width=0.5pt] table [x=k,y expr={\func(5,3,10)},col sep=comma] {./new_figures/_n3_p10_df5_MC100_cond10.txt};
    \end{semilogxaxis}

\begin{semilogxaxis}[
        width  = 5.5cm,
        height =4cm,
        at     ={(0.5\linewidth,0)},
        xlabel      = {\tiny$K$},
        yticklabels = {\empty},
        %
        ymin   = -50,
        ymax   = 10,
        %
        title = {\footnotesize$\nu=100$},
         legend style={at={(0,-0.35)},
     font=\tiny,
                    anchor=north,
                    legend columns=-1},
        ]
\addplot[color=myblue,opacity=0.2,line width=0.1pt, forget plot, name path=A] table [x=k,y expr=20*log10(\thisrow{wishart_err_riem_mean}+\thisrow{wishart_err_riem_std}),col sep=comma] {./new_figures/_n3_p10_df100_MC100_cond10.txt};

\addplot[color=myblue,opacity=0.2,line width=0.1pt, forget plot, name path=B] table [x=k,y expr=20*log10(\thisrow{wishart_err_riem_mean}-\thisrow{wishart_err_riem_std}),col sep=comma] {./new_figures/_n3_p10_df100_MC100_cond10.txt};

\addplot[color=myblue,opacity=0.2, forget plot] fill between[of=A and B];

\addplot[color=myblue,line width=0.9pt,mark=triangle,mark size=3pt] table [x=k,y expr=20*log10(\thisrow{wishart_err_riem_mean}),col sep=comma] {./new_figures/_n3_p10_df100_MC100_cond10.txt};
\addlegendentry{\tiny$\widehat{\MAT\Sigma}^\mathcal{N}_K$};
\addplot[color=myorange,opacity=0.2,line width=0.1pt, forget plot, name path=A] table [x=k,y expr=20*log10(\thisrow{twishart_err_riem_mean}+\thisrow{twishart_err_riem_std}),col sep=comma] {./new_figures/_n3_p10_df100_MC100_cond10.txt};

\addplot[color=myorange,opacity=0.2,line width=0.1pt, forget plot, name path=B] table [x=k,y expr=20*log10(\thisrow{twishart_err_riem_mean}-\thisrow{twishart_err_riem_std}),col sep=comma] {./new_figures/_n3_p10_df100_MC100_cond10.txt};

\addplot[color=myorange,opacity=0.2, forget plot] fill between[of=A and B];

\addplot[color=myorange,line width=1.1pt,mark=square,mark size=1.5pt] table [x=k,y expr=20*log10(\thisrow{twishart_err_riem_mean}),col sep=comma] {./new_figures/_n3_p10_df100_MC100_cond10.txt};
\addlegendentry{\tiny$\widehat{\MAT\Sigma}_K$};
 \addplot[color=black,dashed,line width=0.6pt] table [x=k,y expr=20*log10(\thisrow{crb}),col sep=comma] {./new_figures/_n3_p10_df100_MC100_cond10.txt}
 ;
\addlegendentry{intrinsic Fisher bound};
\addplot[color=A5,dashed,line width=0.6pt] table [x=k,y expr={\func(100,3,10)},col sep=comma] {./new_figures/_n3_p10_df100_MC100_cond10.txt};
\addlegendentry{Wishart bound};
    \end{semilogxaxis}

\end{tikzpicture}

%% file: supplementary_arxiv.tex
\vspace{-0.1cm}
\begin{proof}[\textbf{Proof of Proposition~\ref{prop:fix_alg}}]
    The proof follows exactly the lines of the proof of the fixed-point algorithm's convergence established in Proposition 5 of \cite{ayadi2024ellipticalw}. 
\end{proof}
\vspace{-0.1cm}
\begin{proof}[\textbf{Proof of Lemma~\ref{lem:bound_proba}}]
    Let $\VEC z \in \mathbb{R}^p$ such that $\|\VEC z\|_2=1$. Let $\MAT Y \sim \mathcal{N}_{p\times n}(\MAT 0, \MAT \Sigma)$. Then, $\frac{\|\MAT Y^\top \VEC z\|_2^2}{\VEC z^\top \MAT \Sigma \VEC z} \sim \chi^2(n) $. Let $\mathcal{Q} \sim \chi^2(\nu)$ such that $\mathcal{Q}$ is independent from $\MAT Y$. Then, $\frac{\sqrt{\nu}}{\sqrt{\mathcal{Q}}} \MAT Y \sim t_{p\times n}(\MAT 0,\MAT\Sigma,\nu)$. \\
    Thus,
    $P(\|\MAT X^\top \VEC z\|_2^2 \leq b)= P(\frac{\nu}{\mathcal{Q}} \| \MAT Y^\top \VEC z \|_2^2\leq b) = P(\frac{\|\MAT Y^\top \VEC z\|_2^2}{\VEC z^\top \MAT \Sigma \VEC z} \leq \frac{\mathcal{Q}b}{\nu \VEC z^\top \MAT \Sigma \VEC z}) \leq P(\frac{\|\MAT Y^\top \VEC z\|_2^2}{\VEC z^\top \MAT \Sigma \VEC z} \leq \frac{\mathcal{Q}b}{\nu \sigma})$, where $\sigma$ is the smallest eigenvalue of $\MAT\Sigma$.
    Using the Markov's inequality and the independence between $\mathcal{Q}$ and ${Y}$, we have $P(\mathcal{Q} \geq \frac{\nu\sigma}{b} \frac{\|\MAT Y^\top \VEC z\|_2^2}{\VEC z^\top \MAT \Sigma \VEC z}) \leq \left({\frac{b}{\nu\sigma}}\right)^{1/4} E[{\mathcal{Q}}^{1/4}] E\left[\left(\frac{\|\MAT Y^\top \VEC z\|_2^2}{\VEC z^\top \MAT \Sigma \VEC z}\right)^{-1/4}\right]$.\\
    Knowing that for any $\tau \sim \chi^2(d)$ and for any $\zeta\in \mathbb{R}$ such that $d+2\zeta>0$, $E[\tau^\zeta]= 2^\zeta \frac{\Gamma(d/2+\zeta)}{\Gamma(d/2)}$ \cite{simon2002probability}, then,  $P(\|\MAT X^\top \VEC z\|_2^2 \leq b)\leq  \left({\frac{b}{\nu\sigma}}\right)^{1/4} \frac{\Gamma(\nu/2+1/4)}{\Gamma(\nu/2)}\frac{\Gamma(n/2-1/4)}{\Gamma(n/2)}:= c b^{1/4}$. Choosing $b = \left(\frac{1-a}{c}\right)^4$ concludes the proof.
\end{proof}

\begin{proof}[\textbf{Proof of Lemma~\ref{lem:bound_inv_bis}}]
Let $a = \frac{\nu+2np}{2(\nu+np)}$. Then, $ \Psi(2np)a >np$. Using Lemma~\ref{lem:bound_proba}, there exists $b$ such that $\forall \|\VEC z\|_2=1,\quad P(\|\MAT X_1^\top \VEC z\|_2^2>b)\geq a$. We  introduce $B = \frac{2np}{b}$, which does not depend on $K$. So, 
\begin{equation}
     \forall \|\VEC z\|_2=1, \ \Psi(bB)P(\|\MAT X_1^\top \VEC z\|_2^2>b) >np.
    \label{eq:contradict}
\end{equation}
    Now, we suppose absurdly that there exists $K$ such that $\|\widehat{\MAT\Sigma}^{-1}_{K}\|>B$. 
We denote $\lambda^*_{K}$ the smallest eigenvalue of $\widehat{\MAT\Sigma}_{K}$ and $\VEC z^*_{K}$ a corresponding eigenvector of norm $1$. Thus, $\|\widehat{\MAT\Sigma}_{K}^{-1}\| = \frac{1}{\lambda^*_{K}}$. Moreover, $\widehat{\MAT\Sigma}_{K}^{-1}-\frac{1}{\lambda^*_K}\VEC z^*_K {\VEC z^*_K}^\top \succeq 0$ as its eigenvalues are $0$ and the inverses of the eigenvalues of $\widehat{\MAT \Sigma}_{K}$ except $\lambda^*_K$. As a consequence, for each $k$, we have $\tr(\widehat{\MAT\Sigma}_{K}^{-1}\MAT S_k)  \geq \frac{1}{\lambda^*_K} {\VEC z^*_K}^\top \MAT S_k \VEC z^*_K \geq B {\VEC z^*_K}^\top \MAT S_k \VEC z^*_K$. As $\Psi$ is non-decreasing, we have $\Psi(\tr(\widehat{\MAT\Sigma}_{K}^{-1}\MAT S_k))  \geq \Psi\left(B {\VEC z^*_K}^\top \MAT S_k \VEC z^*_K\right)$.\\
From the fixed-point equation \eqref{eq:fixed_true}, we have $n\MAT I_p= \frac{1}{K} \sum_{k=1}^K u(\tr(\widehat{\MAT\Sigma}_{K}^{-1}\MAT S_k))\widehat{\MAT\Sigma}_{K}^{-1}\MAT S_k.$ By applying the trace operator, we get $np = \frac{1}{K} \sum_{k=1}^K\Psi\big(\tr(\widehat{\MAT\Sigma}_{K}^{-1}\MAT S_k)\big) \geq \frac{1}{K} \sum_{k=1}^K \Psi\big(B{\VEC z^*_K}^\top \MAT S_k \VEC z^*_K\big)$.
Then, the application of the expectation yields $ np  \geq E\left[\Psi\left(B {\VEC z^*_K}^\top \MAT S_1 \VEC z^*_K\right)\right]\geq E\left[\Psi\left(B{\VEC z^*_K}^\top \MAT S_1 \VEC z^*_K\right) \mathbbm{1}({z^*_K}^\top \MAT S_1 \VEC z^*_K >b)\right]$. As $\Psi$ is non-decreasing, we get $np\geq \Psi(Bb) P\left({\VEC z^*_K}^\top \MAT S_1 \VEC z^*_K >b\right)$ \textit{i.e.},
\begin{equation}
\begin{split}
    np  
    &\geq \Psi(Bb) P\left(\|\MAT X_1^\top  \VEC z^*_K \|_2^2>b\right),
\end{split}
\label{eq:bound_inv2}
\end{equation}
The inequality \eqref{eq:bound_inv2} contradicts \eqref{eq:contradict}. 
This is enough to conclude.
\end{proof}
\begin{proof}[\textbf{Proof of Lemma~\ref{lem:bound_norm}}]
From Equation \eqref{eq:fixed_true}, we have $\forall r>0$, $\forall \VEC z\in \mathbb{R}^p$, $\forall K \in \mathbb{N}^*$, 
\vspace{-0.2cm}
\begin{equation}
\begin{split}
        \frac{1}{r} \VEC z^\top F(r\MAT I_p)\VEC z 
        &\leq \frac{1}{nK}\sum_{k=1}^K \Psi\left(\frac{\tr(\MAT S_k)}{r}\right), 
        \end{split}
        \label{eq:add}
\end{equation}
since $0\leq \VEC z^\top \MAT S_k \VEC z\leq \tr(\MAT S_k)$.
Let us prove that $\underset{r\to+\infty}{\lim}\underset{K\to+\infty}{\lim}\frac{1}{K}\sum_{k=1}^K\Psi\left(\frac{\tr(\MAT S_k)}{r}\right)=0$. To do so, we start with the almost sure point-wise convergence of $T_K:r \mapsto \Psi\left(\frac{\tr(\MAT S_k)}{r}\right)$ using the strong law of large numbers. Let $r>0$.
The variables $\Psi\left(\frac{\tr(\MAT S_k)}{r} \right)$'s are IID with finite variance (since $\Psi(t)\leq \nu+np$).
Thus, using the strong law of large numbers: \begin{equation}
\label{eq:strong_law}
\frac{1}{K}\sum_{k=1}^K\Psi\left(\frac{\tr(\MAT S_k)}{r} \right) \overset{\textup{a.s.}}{\underset{K \to +\infty}{\longrightarrow}}E\left[\Psi\left(\frac{\tr(\MAT S_1)}{r} \right)\right],
\end{equation}
\emph{i.e.}, $T_K$ converges point-wisely and a.s. to $T:r\mapsto E\left[\Psi\left(\frac{\tr(\MAT S_1)}{r} \right)\right]$ over $]0,+\infty[$. Notice that $T_K$ and $T$ are continuous (since $\Psi$ is continuous). Moreover, for each $K$, $r\mapsto T_K(r)$ are non-increasing (since $\Psi$ is non-decreasing). Then, the second Dini's theorem ensures the almost sure uniform convergence of $T_K$ to $T$ and consequently, 
    $\underset{r\to+\infty}{\lim}\underset{K \to+\infty}{\lim} T_K(r)=\underset{K \to+\infty}{\lim}\underset{r\to+\infty}{\lim}T_K(r)=0,$  a.s..
Hence, from Equation~\eqref{eq:add}, $\underset{r\to+\infty}{\lim}\underset{K \to+\infty}{\lim}\ \underset{\|\VEC z\|_2=1}{\sup}\frac{1}{r} \VEC z^\top F(r\MAT I_p)\VEC z =0$ a.s.. Thus, $\exists A >0$ such that $\forall r\geq A $, $\underset{K \to+\infty}{\lim}\underset{\|\VEC z\|_2=1}{\sup}\VEC z^\top F(r\MAT I_p)\VEC z \leq r$, \emph{i.e.}, $\underset{K \to+\infty}{\lim}F(r\MAT I_p)\preceq r\MAT I_p$; in particular, $\underset{K \to+\infty}{\lim} F( A  \MAT I_p)\preceq A \MAT I_p$ a.s..
Now, let $(\MAT W_{t})_{t\in \mathbb{N}}$ be such that $\MAT W_{0}= A \MAT I_p$ and ${\MAT W}_{t+1} = F({\MAT W}_{t})$. For sufficiently large $K$, we have already proved in Lemma~\ref{lem:base} that a.s. ${\MAT W}_{t} \underset{t\to+\infty}{\longrightarrow} \widehat{\MAT\Sigma}_{K,\nu}$ and ${\MAT W}_{t+1} \preceq {\MAT W}_{t}$. Thus, $\|\widehat{\MAT\Sigma}_{K,\nu}\| \leq \|\MAT W_{0}\|$. This concludes the proof.
    \end{proof}
\begin{proof}[\textbf{Proof of Proposition~\ref{prop:consist}}]
    The proof is very close to the proof of the consistency of the center MLE for the $t$-Wishart distribution as done in~\cite{ayadi2024ellipticalw}. 
    \end{proof}

\begin{proof}[\textbf{Proof of Proposition~\ref{prop:normal}}]
    The proof follows exactly the lines of the proof of the asymptotic normality and the intrinsic Fisher efficiency of the center MLE for the $t$-Wishart distribution, done in Propositions 10 and 11 of~\cite{ayadi2024ellipticalw}. 
\end{proof}